\documentclass[conference]{IEEEtran}
\usepackage{newtxtext}
\usepackage{amsmath,amssymb}
\usepackage{graphicx,array,booktabs,tabularx}
\usepackage[table]{xcolor}
\usepackage[numbers]{natbib}
\usepackage[unicode,hidelinks]{hyperref}
\usepackage{eso-pic}
\graphicspath{{figures/}}

\makeatletter
\renewcommand{\@IEEEauthorblockAtopspace}{4pt}
\makeatother
\begin{document}
\title{%
  \makebox[\textwidth][l]{%
    \includegraphics[width=1.6in]{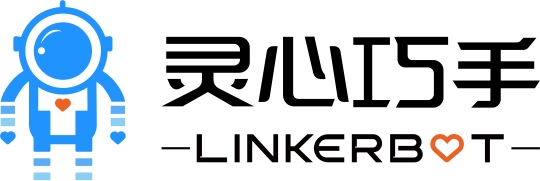}%
  }\\[5pt]
  CrossMemVLA: Anchor-Event Memory Coupling for Vision-Language-Action Models%
}
\author{
  \IEEEauthorblockN{
    Wei Chai\textsuperscript{1,2,*},
    Jiahao Zhu\textsuperscript{1,*},
    Hongqing Liu\textsuperscript{1,*},
    Di Wu\textsuperscript{1,3},
    Xuetao Xing\textsuperscript{1,\ensuremath{\dagger}},
    Huaxia Xia\textsuperscript{1}
  }
  \IEEEauthorblockA{
    \textsuperscript{1}Linkerbot EvoLabs \quad
    \textsuperscript{2}Beihang University \quad
    \textsuperscript{3}Southeast University
  }
  \IEEEauthorblockA{
    \textsuperscript{*}Equal contribution \quad
    \textsuperscript{\ensuremath{\dagger}}Corresponding author
  }
}

\maketitle
\begin{abstract}
In long-horizon manipulation, task-relevant visual cues may disappear from view, while similar observations can correspond to different execution stages, requiring robots to recover historical visual evidence and infer task progress from past events. These two processes are interdependent: task progress determines which historical visual evidence is relevant, while that visual evidence, in turn, helps resolve ambiguities in progress inference. Jointly addressing visual evidence retrieval and task progress estimation under a limited memory budget therefore poses a key challenge. To address this challenge, we introduce CrossMemVLA, a sparse predictive memory framework that augments pretrained vision--language--action (VLA) models through anchor--event memory coupling. Visual anchor memory jointly learns keyframe selection and compact visual encoding, storing local candidate features paired with summaries of their source frames. Semantic event memory represents execution history as phase--status records and combines this history with current observations to construct progress-aware queries. The coupling mechanism is bidirectional: progress-aware queries guide dynamic selection of relevant local features within stored anchors, while selected visual evidence is fused with event history for current event recognition and multi-horizon future event prediction. Shared visual evidence and event prediction distributions jointly condition VLA action generation through bounded-length prefixes. Across 17 tasks in RMBench and RoboTwin-MeM, CrossMemVLA achieves mean success rates of 83.2\% and 84.0\%, respectively, outperforming the corresponding EventVLA configurations by 15.4 and 8.8 percentage points. On three real-robot tasks, CrossMemVLA achieves 70.7\% mean success, compared with 1.3\% for $\pi_{0.5}$ and 44.0\% for EventVLA on the same bimanual platform.
\end{abstract}

\section{Introduction}
\label{sec:intro}
\begin{figure*}[t]
  \centering
  \includegraphics[width=\textwidth,trim=0bp 7bp 0bp 1bp,clip]{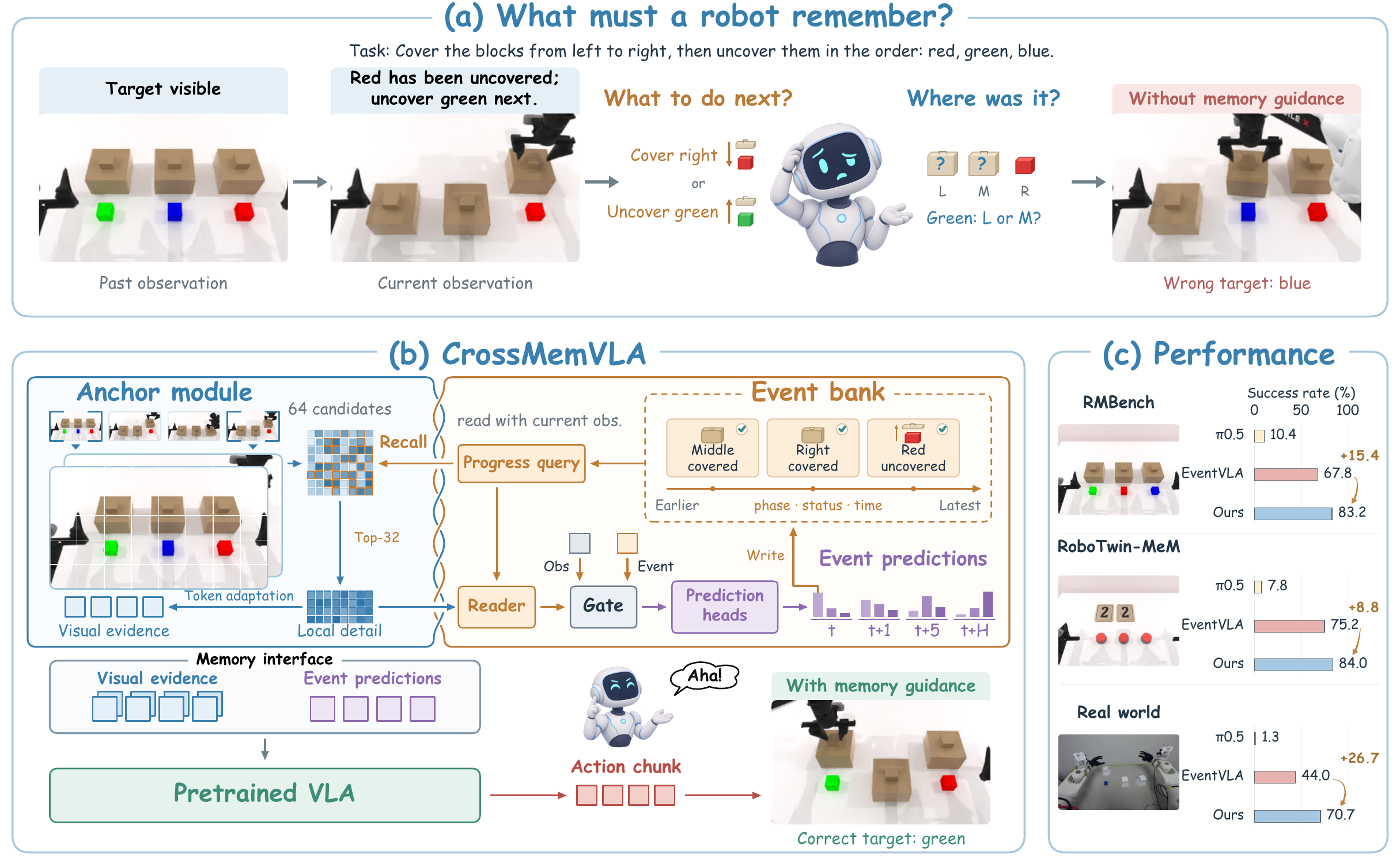}
  \caption{\textbf{Motivation and overview of CrossMemVLA.}
  (a) Cover Blocks requires historical visual evidence to recover information about the target and
  event history to track task progress.
  (b) Bidirectional coupling between the two memories coordinates visual evidence retrieval and
  event inference. The shared visual evidence and event predictions jointly condition action
  generation.
  (c) Performance of CrossMemVLA and representative baselines on simulated and real-robot tasks.}
  \label{fig:intro}
\end{figure*}
Vision--language--action (VLA) models combine pretrained vision--language representations with robot
action learning, enabling them to generate actions from visual observations and natural-language
instructions~\cite{pi05}. In long-horizon manipulation under partial observability, however,
information that determines later actions may appear only briefly in an earlier interaction and then
be occluded or removed~\cite{rmbench}. In Cover Blocks (Fig.~\ref{fig:intro}(a)), for example, the
robot must first cover the blocks and then uncover them in a specified color order. Once the blocks
are occluded, the current observation does not directly reveal the correspondence between colors and
locations. Even after recovering this correspondence, the policy must use the uncovering operations
it has already completed to determine the current target. Long-horizon manipulation therefore
requires both retrieving relevant visual evidence from past observations and accurately inferring
task progress.

Prior work improves the ability of VLA models to use historical information through perceptual and
cognitive memory retrieval~\cite{memoryvla}, predictive keyframe selection~\cite{eventvla,keymemvla},
and historical video context~\cite{simplememvla}. Building on this work, we examine how visual
evidence retrieval and event inference work together. A single past observation can provide cues for
different phases, with the relevant local evidence changing as the task progresses. The current
observation and event history may also be insufficient to resolve ambiguities in event inference.
Retaining more past observations increases context overhead, while excessive compression may
discard visual details. The central question is therefore how to coordinate visual evidence retrieval
and task progress inference within a limited memory budget.

After uncovering the red block in Cover Blocks, the robot can still query the same pre-occlusion
keyframe to locate the green block, although the relevant local evidence has changed. Even when the
event history indicates prior progress, the correspondence between colors and locations in the
stored anchor helps identify the target of the current operation while the block remains hidden.
This motivates two testable hypotheses. \textbf{H1.} Given the same set of visual candidates and
readout budget, dynamically retrieving local evidence using the current observation and event history
can improve the task success rate over fixed local feature selection. \textbf{H2.} When historical
visual evidence is used directly for action generation, also using the selected evidence for event
inference can further improve the task success rate.

We propose CrossMemVLA (Fig.~1(b)), a sparse predictive memory framework coupling visual Anchor Memory and semantic Event Memory. Anchor Memory jointly learns keyframe selection and compact content encoding; Event Memory stores phase--status records. Their bidirectional coupling uses progress-aware queries from event history and current observations to guide dynamic retrieval within anchors, while fusing retrieved evidence with these inputs for current event recognition and multi-horizon future event prediction. Temporally filtered current predictions update Event Memory, providing updated progress information to guide subsequent retrieval. Shared visual evidence and event prediction distributions are encoded as bounded-length visual and semantic prefixes, respectively, jointly conditioning action generation.

We evaluate CrossMemVLA on 17 benchmark tasks across RMBench and RoboTwin-MeM and on three real-robot
tasks. The mean success rates on RMBench, RoboTwin-MeM, and the real-robot tasks are $83.2\%$,
$84.0\%$ and $70.7\%$, respectively. Our contributions are summarized as follows:
\begin{itemize}
  \item We introduce CrossMemVLA, a sparse predictive memory framework that couples visual Anchor Memory with semantic Event Memory for historical evidence retrieval and task progress estimation in long-horizon manipulation. Shared visual evidence and event prediction distributions jointly condition action generation through bounded-length visual and semantic prefixes.
  \item We design a bidirectional coupling mechanism: progress-aware queries dynamically retrieve relevant local features within stored anchors, while retrieved evidence supports current event recognition and multi-horizon future event prediction.
  \item CrossMemVLA achieves higher mean success rates than representative simulation baselines and outperforms $\pi_{0.5}$ and EventVLA on real robots. Experiments and ablations support anchor--event coupling.
\end{itemize}

\begin{figure*}[t]
 \centering
 \includegraphics[width=\textwidth,trim=0bp 12bp 0bp 11bp,clip]{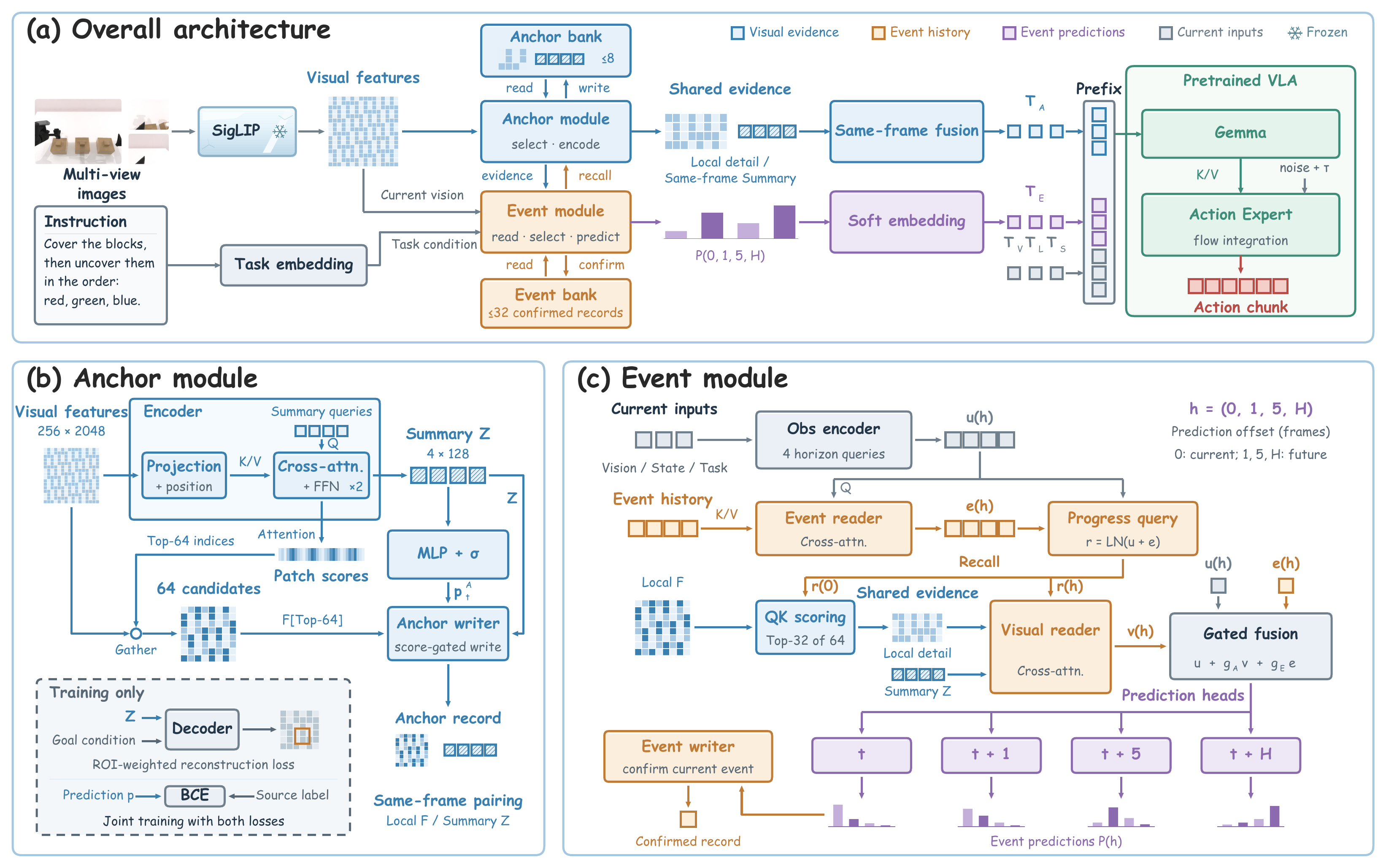}
 \caption{\textbf{CrossMemVLA architecture.}
 (a) Visual evidence retrieval and event inference couple the two memories in both directions.
 The visual and semantic prefixes jointly condition the pretrained VLA.
 (b) The Anchor module jointly learns observation retention scoring and content encoding. It stores
 local candidates paired with a same-frame summary. The region reconstruction decoder is used only
 during training.
 (c) The Event module constructs progress-aware queries, retrieves shared visual evidence, and fuses
 the current representation with the two memory readouts to predict current and future events at
 multiple horizons. Only current predictions that pass temporal confirmation are written back to
 Event Memory.}
 \label{fig:method}
\end{figure*}

\section{Related Work}
\label{sec:related}
\textbf{Memory representation and evidence selection.}
A visual cue may disappear from view long before it becomes relevant to an action.
Memory architectures differ in when they select evidence from past observations.
SimpleMemVLA~\cite{simplememvla} presents sampled observations as timestamped video,
allowing the backbone to attend to past frames at each decision.
MemoryVLA~\cite{memoryvla} stores perceptual details and high-level semantic representations
in separate streams. It queries both streams with current features, uses learned gates to
fuse the retrieved and current representations, and merges redundant entries to limit
memory growth. Sparse visual memories explicitly select which frames to retain.
EventVLA~\cite{eventvla} supplements the initial frame and a short window of
recent observations with keyframes captured during interaction. Its Keyframe Evidence
Memory predicts which steps in the upcoming action chunk are likely to provide useful
visual evidence and stores the observations acquired at those steps.
Dual-Stream Memory~\cite{dualstream} aggregates patch--instruction relevance scores to
select frames and encodes each selected frame at multiple spatial scales. A parallel
recurrent stream tracks execution progress.

\textbf{Task progress modeling and memory use.}
Hierarchical policies use past observations to decide which subtask to execute and when
to switch. MemER~\cite{memer} combines selected keyframes with recent observations to
generate instructions for a low-level policy. Mem-0~\cite{rmbench} invokes its planner
when it detects subtask completion, passing along the final observation and a description
of the completed subtask.
Progress estimates can also guide memory updates.
KC-VLA~\cite{kcvla} uses phase-specific queries to detect keyframes that mark the
completion of successive phases. KeyMemVLA~\cite{keymemvla} infers the current subtask
from the instruction, observations, and stored keyframes. The inferred subtask guides
both action generation and the timing of future memory writes.
External interventions can undo completed steps or advance a task unexpectedly.
Meituan-Robotics-0~\cite{mr0} uses event summaries and associated keyframes to reassess
its plan as conditions change. RoboRAM~\cite{roboram} matches the current observation
to a point on a timeline of observed and predicted states, allowing its memory pointer
to move backward or forward.

\textbf{Temporal conditioning for action generation.}
The current task phase may specify the next operation while leaving its spatial target
ambiguous. TaskAnchor~\cite{taskanchor} appends a task-state coordinate learned from
milestone annotations to the instruction. To distinguish actions within a phase, it uses
a history-conditioned residual to update the current visual tokens.
Predictions of future phases or visual states can also guide action generation.
PhasePlan~\cite{phaseplan} predicts a phase distribution for each action in the upcoming
chunk and uses it to modulate the corresponding action token.
MemoryVLA++~\cite{memoryvlapp} uses a video world model to predict future states in
latent space. It fuses these predictions with current features and retrieved memories
to condition the action expert.

\section{Method}
\label{sec:method}

\subsection{Visual Anchor Memory and Semantic Event Memory}
\label{sec:method_overview}

CrossMemVLA couples visual memory of spatial details with semantic memory of confirmed progress (Fig.~\ref{fig:method}). Event history guides retrieval from the same anchor across phases. Retrieved evidence supports event prediction and conditions actions alongside predicted event distributions.

\textbf{Visual Anchor Memory.}
Summary queries aggregate frozen SigLIP features from the current main view into a same-frame summary \(Z_i\) for observation retention scoring. Each anchor stores \(Z_i\), the top 64 local candidates \(F_i\) ranked by aggregation attention, and their spatial indices \(I_i\) in the source feature map.

We annotate key intervals in the demonstrations according to task phase and evidence visibility to train the retention scorer. Within these intervals, valid regions of interest (ROIs) mark target objects or spatial references and guide reconstruction of frozen features from the same frame, helping preserve task-relevant local details.

\textbf{Semantic Event Memory.}
Event Memory chronologically stores confirmed phase--status pairs with write times to distinguish progress under similar observations. Each manipulation phase has status \textit{ongoing} or \textit{success}. Horizon-specific queries encode fused current multi-view observations, proprioception with short-term differences, and the task embedding as \(u_t^{(h)}\) for \(h\in\{0,1,5,H\}\) frames from the current observation.

\subsection{Anchor--Event Memory Coupling}
\label{sec:method_interaction}

\begin{figure}[t]
  \centering
  \includegraphics[width=\columnwidth]{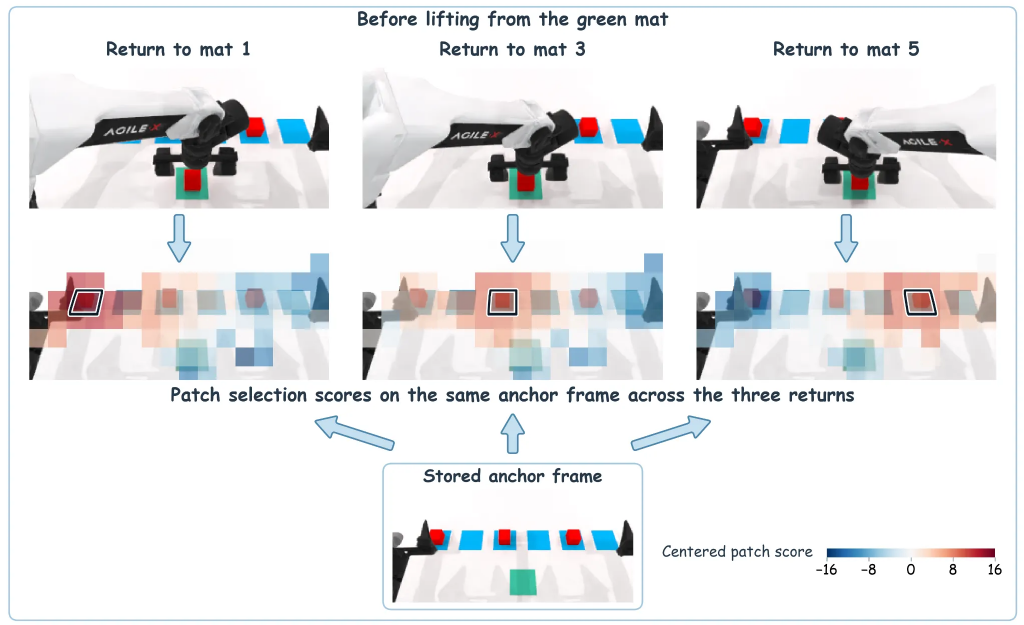}
  \caption{\textbf{Progress-guided local retrieval.} When the model queries the same historical
  anchor across three block-return phases, the highest-scoring retrieved regions shift with
  the target mat.}
  \label{fig:local_retrieval}
\end{figure}

\textbf{Progress-guided local retrieval.}
The same past observation can provide visual evidence for multiple manipulation phases, and the
relevant local regions change with task progress. At anchor write time, the model retains a subset of regions as candidates, providing an initial filter against irrelevant background information. At read time, it selects the local evidence needed for the current step. At step
\(t\), the model first uses the current-observation representation \(u_t^{(h)}\) for each horizon
to retrieve existing phase and status records from the pre-update Event Memory
\(\mathcal{M}^{E}_{t-1}\). It then combines that representation with the event readout to obtain the
progress-aware query \(r_t^{(h)}\) as follows.
\begin{equation}
\begin{aligned}
e_t^{(h)} &= \operatorname{Read}_{E}
    \bigl(u_t^{(h)},\mathcal{M}^{E}_{t-1}\bigr),\\
r_t^{(h)} &= \operatorname{LN}\bigl(u_t^{(h)}+e_t^{(h)}\bigr).
\end{aligned}
\label{eq:progress_query}
\end{equation}
The model uses the progress-aware query \(r_t^{(0)}\) for the current horizon to rescore the local
candidates in each valid anchor and adds the embedding of the corresponding spatial position \(j\)
to each candidate key. The local scores and selected regions are given by
\begin{equation}
\begin{aligned}
s_{tij} &=
    \frac{(W_Q r_t^{(0)})^{\top}
          (W_K F_{i,j}+E_{\mathrm{pos}}(j))}{\sqrt{d_k}},\\
J_{t,i} &= \operatorname{TopK}_{j\in I_i}(s_{tij},32).
\end{aligned}
\label{eq:local_retrieval}
\end{equation}
The model determines the shared selection once per observation step. Predictions at all horizons
read from the same set of local regions, and the action policy uses the same selection to retrieve
the corresponding local visual features. In Fig.~\ref{fig:local_retrieval}, the current observations
are similar across three phases of returning blocks to their target mats. When the model queries
the same anchor, the highest-scoring regions shift with the target mat.

\textbf{Event prediction from shared visual evidence.}
Selected local regions from past observations supply cues about objects or locations no longer
visible in the current view. These cues provide visual evidence for identifying the manipulation
phase and determining whether it is complete. When completion depends on restoring an earlier
spatial relationship, the historical evidence provides a reference for assessing the current state.
The Anchor module supplies this evidence to the event predictor, helping it distinguish between
manipulation phases and completion statuses when current observations are similar. For event
prediction at horizon \(h\), the evidence enters gated fusion as the visual representation
\(v_t^{(h)}\). The predictor computes a visual gate \(g_{A,t}^{(h)}\) and an event gate
\(g_{E,t}^{(h)}\) from the current-observation representation and the two memory readouts. These
gates regulate the respective contributions of historical visual evidence and existing event
records to the prediction at that step, yielding the fused representation
\begin{equation}
\bar u_t^{(h)}
= u_t^{(h)}
+ g_{A,t}^{(h)} \odot v_t^{(h)}
+ g_{E,t}^{(h)} \odot e_t^{(h)} .
\label{eq:event_fusion}
\end{equation}
Each horizon-specific prediction head uses the fused representation to output a joint
distribution \(P_t^{(h)}\) over phase and execution status. A current prediction that passes
temporal confirmation is written back to Event Memory after the reads at that step, providing
updated progress information for subsequent anchor retrieval.

\subsection{Action Conditioning with Visual and Semantic Prefixes}
\label{sec:method_action}

Cross-attention uses selected local features as queries and their same-frame summary as keys and values. The residual readout adds visual context. Each event distribution weights class embeddings \(E_c\) over plausible phase--status pairs. The embedding \(E_h^{\mathrm{hor}}\) distinguishes current and future horizons. The resulting conditions are
\begin{equation}
\begin{aligned}
T^A_{t,i} &= F_i[J_{t,i}]
   + \operatorname{Attn}\bigl(F_i[J_{t,i}],Z_i\bigr),\\
T^{E,h}_t &= \sum_c P_t^{(h)}(c) E_c + E_h^{\mathrm{hor}} .
\end{aligned}
\label{eq:visual_prefix}
\end{equation}
The model encodes fused visual features by their source spatial positions and masks invalid anchors. These features and multi-horizon event embeddings join current visual input, task instructions, and proprioceptive state in the action prefix.

\begin{table*}[!t]
    \centering
    \caption{\textbf{RMBench.} Success rates (\%) on the nine official tasks.}
    \label{tab:exp_rmbench}
    \footnotesize
    \setlength{\tabcolsep}{2.5pt}
    \renewcommand{\arraystretch}{1.08}
    \newcommand{\RMBhead}[1]{\makebox[\linewidth][c]{\scriptsize\strut#1}}
    \begin{tabularx}{\textwidth}{@{}l*{12}{>{\centering\arraybackslash}X}@{}}
        \toprule
        & \multicolumn{6}{c}{Single-memory \(M(1)\)}
        & \multicolumn{5}{c}{Multi-memory \(M(n)\)}
        & \\
        \cmidrule(lr){2-7}\cmidrule(lr){8-12}
        & \RMBhead{Observe}
        & \RMBhead{Rearrange}
        & \RMBhead{Put Back}
        & \RMBhead{Swap}
        & \RMBhead{Swap}
        &
        & \RMBhead{Battery}
        & \RMBhead{Blocks}
        & \RMBhead{Cover}
        & \RMBhead{Press}
        &
        & \\
        \textbf{Method}
        & \RMBhead{and Pick Up}
        & \RMBhead{Blocks}
        & \RMBhead{Block}
        & \RMBhead{Blocks}
        & \RMBhead{T}
        & \RMBhead{\textbf{Avg.}}
        & \RMBhead{Try}
        & \RMBhead{Ranking Try}
        & \RMBhead{Blocks}
        & \RMBhead{Button}
        & \RMBhead{\textbf{Avg.}}
        & \RMBhead{\textbf{Overall}} \\
        \midrule
        MemER~\cite{memer}
            & 7 & 17 & 0 & 14 & 7 & 9.0
            & 27 & 0 & 6 & 0 & 8.3 & 8.7 \\
        $\pi_{0.5}$~\cite{pi05}
            & 9 & 13 & 11 & 24 & 15 & 14.4
            & 16 & 6 & 0 & 0 & 5.5 & 10.4 \\
        MemoryVLA (QwenOFT)~\cite{memoryvla}
            & 2 & 53 & 81 & 76 & 9 & 44.2
            & 33 & 53 & 69 & 0 & 38.8 & 41.7 \\
        Mem-0~\cite{rmbench}
            & 4 & 89 & 90 & 67 & 14 & 52.8
            & 28 & 18 & 68 & 0 & 28.5 & 42.0 \\
        NativeMEM~\cite{nativemem}$^{\dagger}$
            & \textbf{44} & 89 & \textbf{100} & 94 & 52 & 75.8
            & 14 & 11 & 32 & 2 & 14.8 & 48.7 \\
        Mem4Act~\cite{mem4act}
            & 22 & \underline{99} & \textbf{100} & \textbf{100} & 63 & 76.8
            & 29 & 26 & \textbf{100} & 10 & 41.3 & 61.0 \\
        KeyMemVLA~\cite{keymemvla}
            & \underline{28} & 84 & \textbf{100} & 80 & \underline{91} & 76.6
            & 36 & 66 & 70 & 26 & 49.5 & 64.6 \\
        EventVLA (VA)~\cite{eventvla}
            & 21 & 96 & \underline{95} & 96 & 87 & 79.0
            & 35 & 81 & 97 & 3 & 54.0 & 67.8 \\
        KeyMemVLA (w/o KPH)
            & 22 & 89 & 76 & 91 & 86 & 72.8
            & 42 & \textbf{100} & \textbf{100} & 8 & 62.5 & 68.2 \\
        IMPRINT (recurrent)~\cite{imprint}
            & 6 & \underline{99} & \textbf{100} & \textbf{100} & \textbf{100} & 81.0
            & 35 & 84 & \textbf{100} & 31 & 62.5 & 72.8 \\
        EvoMem-VLA~\cite{evomemvla}
            & \underline{28} & \textbf{100} & 92 & \textbf{100}
            & \textbf{100} & \textbf{84.0}
            & \underline{44} & \underline{96} & 96 & \textbf{70}
            & \underline{76.5} & \underline{80.7} \\
        \midrule
        \rowcolor{gray!12}
        \textbf{CrossMemVLA (Ours)}
            & 17 & \textbf{100} & \textbf{100} & \underline{98}
            & \textbf{100} & \underline{83.0}
            & \textbf{78} & \underline{96} & \underline{99} & \underline{61}
            & \textbf{83.5} & \textbf{83.2} \\
        \bottomrule
    \end{tabularx}
    \par\vspace{6pt}
    \footnotesize\raggedright
    $^{\dagger}$NativeMEM results are from Mem4Act~\cite{mem4act}, including the original results and
    additional reproductions. Bold and underlining mark the best and second-best results, respectively.
    KPH denotes the keyframe prediction head. VA denotes the visual-anchor configuration.
\end{table*}

\subsection{Staged Training and Online Updates}
\label{sec:method_training}

\textbf{Training.}
We train Anchor for retention scoring and content encoding with the visual encoder frozen. With Anchor frozen, classification of current and future events trains Event and the retriever. During cold-start training, we update the event history using ground-truth phase–status labels. After this stage, we use the model’s current-frame event predictions to update the same history. Future offsets beyond completed trajectories receive \textit{Complete}, with other missing supervision masked. Finally, we freeze both memory modules and adapt the action policy using shared visual evidence and multi-horizon event predictions.

\textbf{Online updates.}
The model selectively updates Anchor Bank, retrieves historical evidence using the current observation and existing event records, and writes temporally confirmed current predictions to Event Bank. Before replanning, it applies this procedure frame by frame through the current observation. Intermediate chunk observations count toward consecutive-frame confirmation. Current-step evidence and multi-horizon event distributions condition the next chunk.

\section{Experiments}
\label{sec:experiments}

We evaluate CrossMemVLA on 17 tasks across two simulation benchmarks
and on three real-robot tasks. The ablations test whether progress-guided
retrieval improves task success (H1) and whether using the retrieved
evidence for event inference yields an additional benefit (H2). We also
examine the contribution of each memory prefix to action generation.
\subsection{Simulation Experiments}
\label{sec:exp_simulation}
\label{sec:exp_setup}
\textbf{Experimental setup.}
We initialize the action policy with pretrained \(\pi_{0.5}\) weights and follow
the staged training procedure in Sec.~\ref{sec:method_training}.
Keyframe and region annotations supervise the Anchor module, while
frame-level phase--status labels supervise the Event module. Both
memories are empty at the start of each trial. During execution, the
policy updates them online without access to ground-truth annotations
or future observations.

We compute task success rate (TSR) as the fraction of trials in which
the robot completes the entire task and report the unweighted mean
across tasks. We use published results for the simulation baselines,
whose training and memory budgets may differ.

\textbf{Implementation details.}
We train separate models for RMBench and RoboTwin-MeM using the same
protocol. All three stages use eight NVIDIA RTX PRO~5000 GPUs
(72\,GB each) and a global batch size of 256. For each task, we use
45 demonstrations to train the memory modules and reserve five for
checkpoint selection.

We train Anchor from scratch for 50,000 steps. To select a checkpoint,
we evaluate keyframe retention at a threshold of 0.7 and choose the
model with the highest mean F1 score across tasks. With Anchor frozen,
we jointly train Event and the local retriever from scratch for 50,000
steps. We update the Event Bank
with ground-truth phase--status pairs for the first 2,000 steps and
with the model's own predictions thereafter.

We evaluate Event checkpoints by replaying validation trajectories
frame by frame, updating the bank solely from predictions.
At the start of each annotated event, we check whether the stored
phase--status sequence exactly matches the preceding event history.
At the end, the reference sequence also includes the current event.
We select the checkpoint that maximizes the average of these two
exact-match rates, giving each task equal weight.

With both memory modules frozen, we fine-tune the action policy for
40,000 steps to predict 36-step action chunks. For evaluation, we use
an exponential moving average of the policy weights with a decay
of 0.999.

Anchor Memory stores up to eight anchors, each with 64 local candidates.
Event Memory stores up to 32 phase--status records. The policy receives
32 visual tokens per valid anchor and one event token for each of four
temporal offsets (\(0,1,5,36\) frames), for a maximum of 260 memory
tokens regardless of episode length.

\textbf{RMBench.}
We evaluate a single policy across all nine official RMBench
tasks~\cite{rmbench}, with 100 trials per task. As shown in
Table~\ref{tab:exp_rmbench}, CrossMemVLA achieves a mean success
rate of 83.2\% (749/900), 15.4 percentage points above the 67.8\%
reported for EventVLA (VA)~\cite{eventvla}. The gap widens from
4.0 percentage points on single-memory tasks \(M(1)\) to 29.5 points
on multi-memory tasks \(M(n)\).

\begin{table}[!t]
    \centering
    \caption{\textbf{RoboTwin-MeM.} Mean success rates (\%) across eight tasks.}
    \label{tab:exp_robotwin}
    \small
    \setlength{\tabcolsep}{4pt}
    \begin{tabularx}{\columnwidth}{>{\raggedright\arraybackslash}Xr}
        \toprule
        Method & 8-task Avg. \\
        \midrule
        Mem-0~\cite{rmbench} & 0.0 \\
        $\pi_{0.5}$~\cite{pi05} & 7.8 \\
        MemER~\cite{memer} & 10.5 \\
        MemoryVLA (QwenOFT)~\cite{memoryvla} & 10.8 \\
        EventVLA (VA)~\cite{eventvla} & 18.0 \\
        EventVLA (VA+KEM)~\cite{eventvla} & \underline{75.2} \\
        \midrule
        \rowcolor{gray!12}
        \textbf{CrossMemVLA (Ours)} & \textbf{84.0} \\
        \bottomrule
    \end{tabularx}
    \par\vspace{6pt}
    \footnotesize\raggedright
    Baselines are from EventVLA~\cite{eventvla}. KEM denotes Keyframe Evidence Memory.
\end{table}

\textbf{RoboTwin-MeM.}
The eight bimanual tasks in RoboTwin-MeM~\cite{eventvla} require the
robot to retain visual cues that appear briefly during interaction
and use them to guide later actions. As shown in
Table~\ref{tab:exp_robotwin}, EventVLA achieves a mean success rate
of 18.0\% with visual anchors alone and 75.2\% with the addition of
Keyframe Evidence Memory (KEM). CrossMemVLA achieves 84.0\%,
outperforming EventVLA (VA+KEM) by 8.8 percentage points.

\subsection{Ablating Bidirectional Coupling and Action Conditioning}
\label{sec:exp_ablation}

\begin{table}[!t]
    \centering
    \caption{\textbf{RMBench ablations.} Nine official tasks plus Place Block Mat
    ($100$ trials per task).}
    \label{tab:exp_ablation9}
    \footnotesize
    \setlength{\tabcolsep}{4pt}
    \renewcommand{\arraystretch}{1.15}
    \begin{tabularx}{\columnwidth}{>{\raggedright\arraybackslash}Xrr}
        \toprule
        \textbf{Variant} & \textbf{TSR (\%)} & \textbf{\(\Delta\) vs.\ full (pp)} \\
        \midrule
        \multicolumn{3}{l}{\textit{Anchor--Event coupling}} \\
        Fixed Top-32 by Anchor attention
            & 76.8 & \(-8.1\) \\
        Event prediction w/o Anchor readout
            & 70.6 & \(-14.3\) \\
        \addlinespace[3pt]
        \multicolumn{3}{l}{\textit{Action conditioning}} \\
        w/o Event prediction tokens
            & 67.6 & \(-17.3\) \\
        w/o visual Anchor tokens
            & 65.5 & \(-19.4\) \\
        \midrule
        \rowcolor{gray!12}
        \textbf{CrossMemVLA (full)}
            & \textbf{84.9} & 0.0 \\
        \bottomrule
    \end{tabularx}
\end{table}

For the ablations, we add 100 trials of \textit{Place Block Mat} to
the 900 official RMBench trials. The full model succeeds in all 100
additional trials, bringing the ten-task mean to 84.9\% (849/1,000).
Table~\ref{tab:exp_ablation9} reports changes relative to this mean.

\textbf{Progress-guided retrieval (H1).}
Both variants read 32 features per anchor. The fixed variant reuses
the features with the highest attention scores at write time. The full model updates the selection at each step using the
current observation and event history. In Fig.~\ref{fig:local_retrieval},
the highest-scoring regions within the same anchor shift with the
target mat despite similar current observations. Across the ten tasks,
dynamic selection yields 84.9\% success compared with 76.8\% for fixed
selection, an 8.1-point difference consistent with H1.

\textbf{Visual evidence for event inference (H2).}
We remove the historical visual readout from the event predictor while
retaining progress-guided retrieval and the visual prefix for the policy.
The predictor must then infer the current phase and its completion
status from the current inputs and event history alone. Although the policy
retains direct access to the selected features, success falls by
14.3 percentage points to 70.6\%. This decline supports H2, suggesting
that visual evidence also benefits control through event inference.

\textbf{Visual and semantic action conditioning.}
We retain bidirectional coupling and remove one prefix at a time.
Without the event prefix, progress still guides visual selection, but
the policy loses direct access to the predicted event distributions.
Success falls to 67.6\%. Without the visual prefix, historical visual
evidence reaches the policy only through event predictions, and success
falls to 65.5\%. These declines of 17.3 and 19.4 percentage points
suggest that the two prefixes provide complementary information.
The event ablation removes all four tokens together and thus assesses
current and future predictions jointly.

\begin{figure}[!t]
    \centering
    \includegraphics[width=\columnwidth]{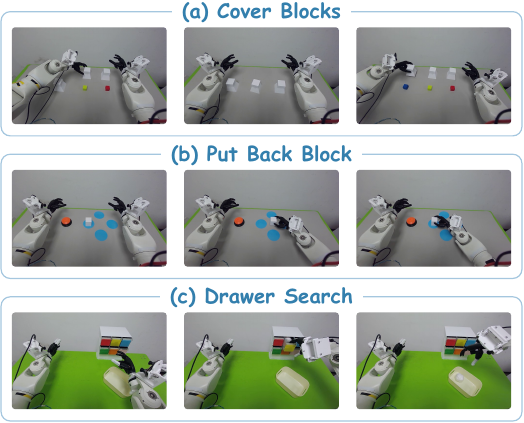}
    \caption{\textbf{Real-robot tasks.}
    (a) Cover Blocks. (b) Put Back Block. (c) Drawer Search.
    Each row shows representative observations from an execution of the corresponding task.}
    \label{fig:real_robot_tasks}
\end{figure}

\subsection{Real-Robot Evaluation}
\label{sec:exp_real}
\textbf{Tasks and protocol.}
We evaluate three tasks on a bimanual platform (Fig.~\ref{fig:real_robot_tasks}).
In \textit{Cover Blocks}, the robot covers three blocks and uncovers
them in a specified color order. Each choice depends on the original
color--location associations and the sequence of blocks already
uncovered. In \textit{Put Back Block}, the robot moves a block to the
center, presses a button, and returns the block to its original position.
In \textit{Drawer Search}, the right arm inspects six drawers in order,
closing each empty drawer before continuing. This restores a similar
view after each inspection, leaving few visual cues about which drawers
remain to be searched. Upon finding the target, the robot places it in
a tray and returns to its initial pose.

For the three tasks, we record 150, 150, and 250 demonstrations,
respectively, at \(30\,\mathrm{Hz}\). We split each dataset into training
and validation sets by trajectory and evaluate each policy over 50
trials per task.

\begin{table}[!t]
    \centering
    \caption{\textbf{Real-robot task success rates (\%).} $50$ trials per task.}
    \label{tab:exp_real3}
    \small
    \setlength{\tabcolsep}{3.2pt}
    \begin{tabularx}{\columnwidth}{>{\raggedright\arraybackslash}Xrrr}
        \toprule
        Task & $\pi_{0.5}$ & EventVLA & Ours \\
        \midrule
        Cover Blocks   & 0.0 & 46.0 & 78.0 \\
        Put Back Block & 4.0 & 68.0 & 92.0 \\
        Drawer Search  & 0.0 & 18.0 & 42.0 \\
        \midrule
        \rowcolor{gray!12}
        \textbf{3-task Avg.} & 1.3 & 44.0 & \textbf{70.7} \\
        \bottomrule
    \end{tabularx}
\end{table}

\textbf{Results.}
CrossMemVLA achieves a mean success rate of 70.7\% (106/150 trials),
compared with 44.0\% for EventVLA and 1.3\% for \(\pi_{0.5}\)
(Table~\ref{tab:exp_real3}). The largest gain over EventVLA occurs on \textit{Cover
Blocks} (46\% to 78\%), which requires both spatial recall and progress
tracking. CrossMemVLA outperforms EventVLA by 24 percentage points on
each of the other two tasks. \textit{Drawer Search} remains the
most challenging task, with a success rate of 42\% (21/50), compared
with 92\% (46/50) on \textit{Put Back Block}.

\section{Conclusion}
\label{sec:conclusion}
We presented CrossMemVLA, a sparse predictive memory framework based on bidirectional Anchor--Event Memory coupling.
The current observation and event history guide local retrieval from visual anchors, and the retrieved evidence in turn supports current event recognition and multi-horizon future prediction. The shared visual evidence
and predicted event distributions jointly condition action generation. CrossMemVLA achieves mean
success rates of 83.2\%, 84.0\% and 70.7\% on RMBench, RoboTwin-MeM, and the three real-robot tasks,
respectively. The ablations validate the effectiveness of bidirectional memory coupling and both
forms of action conditioning. These results show that jointly modeling historical visual evidence
retrieval and task progress inference is an effective way to improve long-horizon manipulation
under a limited memory budget. 

\clearpage
\bibliographystyle{plainnat}
\bibliography{references_display}
\end{document}